\documentclass[conference]{IEEEtran}
\IEEEoverridecommandlockouts
\usepackage{amsfonts}
\usepackage{xcolor}
\usepackage{graphicx}
\usepackage{amsmath}
\usepackage{amssymb}
\usepackage{stfloats}
\usepackage{array}
\usepackage{booktabs} 
\usepackage{colortbl}
\definecolor{CTblue}{RGB}{235,235,235}
\usepackage{url} 
\usepackage[linesnumbered,ruled,commentsnumbered]{algorithm2e}
\usepackage{cite}

\usepackage{hyperref}
\newcolumntype{C}{>{\centering\arraybackslash}X}
\hypersetup{
colorlinks=true,
linkcolor=blue,
filecolor=purple,      
urlcolor=blue,
citecolor=green,
}

\begin{document}

\title{\vspace{0.25in}
Leveraging Lifelong Learning for Automated Vehicles with Biological Intelligence: Paradigm and Validation in Motion Forecasting}

\author{Zirui Li, 
Yunlong Lin, 
Haohan Yang, 
Xiaocong Zhao,
Lei Yang, 
Chen Lv,~\IEEEmembership{Senior Member,~IEEE}
\thanks{This work was supported by the Nanyang Technological University (NTU) AI-for-X Postdoctoral Fellowship of National Research Foundation (NRF) under Grant 026374-00006}
\thanks{Zirui Li, Haohan Yang, Lei Yang and Chen Lv are with the School of Mechanical and Aerospace Engineering, Nanyang Technological University, Singapore, 639798.}
\thanks{Yunlong Lin is with the School of Mechanical Engineering, Beijing Institute of Technology, Beijing 100081, China, and is also with the School of Computation and Information Technology, Technical University of Munich, Germany, 85748.}
\thanks{Xiaocong Zhao is with Key Laboratory of Road and Traffic Engineering, Ministry of Education, Tongji University, Shanghai, China.}
\thanks{Corresponding author: Chen Lv}
}

\maketitle

\begin{abstract}
Deep neural networks (DNNs) have been widely adopted in automated vehicles (AVs) due to the strong capability in modeling complex and multi-modal information. Because traffic environments evolve continuously, DNNs deployed in AVs typically need to be fine-tuned on newly collected data to maintain and improve performance. However, such continual updates often cause the model to progressively overwrite previously learned knowledge, a phenomenon known as \textit{catastrophic forgetting}. This challenge induces a fundamental trade-off between memory stability, to retain past knowledge, and learning plasticity, to efficiently adapt  to new information. To address the stability–plasticity dilemma, this paper proposes a new paradigm for leveraging lifelong learning in AVs with biological intelligence, termed \textbf{BioMeM}. It is inspired by the hippocampal circuit in neuroscience, where pattern separation encourages diverse, non-overlapping memory representations, and pattern completion retrieves task-relevant memories to enable rapid adaptation through complementary learning. BioMeM is validated on motion forecasting using the INTERACTION dataset spanning three countries. Experimental results demonstrate that BioMeM achieves a better trade-off between stability and plasticity, significantly mitigating forgetting in past tasks while improving forecasting performance in newly encountered ones. These findings offer a practical direction for improving post-deployment performance of DNN-based intelligent transportation systems.
\end{abstract}


\IEEEpeerreviewmaketitle

\section{Introduction}
Automated vehicles (AVs), as an representative platform for intelligent systems, has integrated a wide range of deep learning techniques, including multimodal environment perception~\cite{li2024bevformer}, traffic scene understanding and situation awareness\cite{wei2021autonomous,li2021hierarchical}, and trustworthy decision making~\cite{ wang2025alpamayo,liu2021decision}. With increasingly mature naturalistic data collection pipelines and advances in high-performance computing, these DNN-embedded modules have substantially improved both driving safety and traffic efficiency for AVs.

However, road environments are highly diverse and continuously evolving, which makes it difficult to collect all possible data in a single effort. Moreover, according to scaling laws~\cite{bi2024deepseek}, as the dataset size grows, the marginal gains in performance tend to diminish because the added data increasingly concentrates in regions with limited informativeness. Therefore, models typically need to keep acquiring new data after deployment to further improve performance~\cite{li2019transferable,lu2019virtual,xu2022transferable,lu2019transfer,li2020importance,li2022personalized}. Many studies have shown that, during continually fine-tuning, DNNs may gradually lose previously learned knowledge. This form of performance degradation is known as \textit{catastrophic forgetting}~\cite{wang2025hide,li2023continual}. In intelligent systems involving human–machine interaction (e.g., AVs), catastrophic forgetting can impair the reliability of DNN modules and subsequently increase risks~\cite{lin2023continual,li2025complementary,yang2025human,lin2026h2c,lin2023rethinking}.

\begin{figure}
    \centering
    \includegraphics[width=0.9\linewidth]{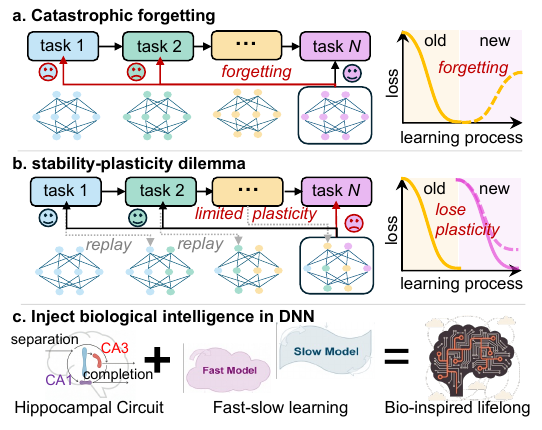}
    \caption{(a) DNN models suffer from catastrophic forgetting in continuously fine-tuning. (b) The stability-plasticity dilemma in retain past knowledge. (c) The newly proposed hippocampal circuit-inspired lifelong learning paradigm, BioMeM.}
    \label{fig:motivation}
\end{figure}

The solutions to address catastrophic forgetting are commonly referred to as \textit{lifelong learning}\footnote{It is also termed continual learning in some studies. In this work, we treat these two terms as equivalent and do not distinguish between them.}~\cite{kudithipudi2022biological}. It aims to mitigate forgetting of previously learned tasks while maintaining strong performance on new tasks or scenarios in a sequential learning process. In general, the ability to adapt to new tasks is known as \textit{learning plasticity}, whereas retaining knowledge from prior tasks is referred to as \textit{memory stability}. As illustrated in the Fig.~\ref{fig:motivation}, improving plasticity typically requires updating DNN parameters to fit newly arriving samples from the data stream. Such updates, however, can induce catastrophic forgetting. Conversely, alleviating forgetting requires the model to preserve knowledge of historical tasks and to account for the influence of historical samples during parameter updates. This leads to the well-known stability–plasticity dilemma, which primarily arises from conflicting parameter updates across tasks at different stages~\cite{dohare2024loss}.

Most lifelong learning research has been developed to mitigate catastrophic forgetting, with representative solutions including architecture-based and replay-based strategies~\cite{wang2024comprehensive}. However, the stability–plasticity dilemma is still underexplored, and existing formulations are mainly validated in simplified settings such as class- or task-incremental classification~\cite{lin2025escaping}. These assumptions do not naturally transfer to AVs (e.g., motion forecasting), where degradation is typically caused by spatiotemporal distribution shifts rather than expansion of the label space~\cite{lin2024continual}. Existing work on lifelong learning for AVs remains sparse. Many studies consider only one side of the stability–plasticity trade-off and therefore do not provide a systematic problem formulation for AV settings~\cite{yang2025safe,huang2023efficient}. Moreover, they typically operate in a task-aware regime, requiring explicit task boundaries or triggers to update memory and representations. This assumption is difficult to satisfy in online domain-incremental learning, where distribution shifts are gradual and task demarcations are unclear or unavailable~\cite{lesort2020continual}.

To address these limitations, we propose BioMeM, a biologically inspired lifelong learning paradigm for AVs that jointly promotes memory stability and learning plasticity. BioMeM is motivated by the hippocampal circuit (HPC), which supports continual acquisition of continuous information through two complementary mechanisms: pattern separation, which reduces representational overlap by encouraging distinctive memories, and pattern completion, which retrieves task-relevant knowledge to facilitate adaptation ~\cite{kudithipudi2022biological,sun2025pattern}. In BioMeM, these principles are operationalized without relying on task boundaries in the data stream. Specifically, memory stability is strengthened by a diversity-oriented buffer that maximizes inter-sample diversity and preserves representative historical knowledge. Learning plasticity is improved through selective replay, where buffer samples most similar to recent observations are prioritized. This design enables efficient transfer of relevant prior experience at each update step. Together, these components alleviate the stability–plasticity dilemma by supporting rapid adaptation to new scenarios while limiting interference with previously learned tasks. The main contributions are threefold:

\begin{itemize}
    \item A systematic formulation of lifelong learning for AVs is presented, including the definition, learning objectives, and the knowledge gap.
    \item A hippocampal circuit-inspired lifelong learning paradigm for AVs is proposed to address the stability–plasticity dilemma under continual fine-tuning without task-boundary information. 
    \item The proposed paradigm is validated in motion forecasting based on the INTERACTION dataset, with the data spanning three countries, over 772,000 vehicles, and 11,187 km of cumulative testing mileage.
\end{itemize}


The rest of this paper is organized as follows. Section~\ref{section_2} introduced the problem formulation of lifelong learning in AVs. The newly proposed biological intelligence-inspired lifelong learning paradigm is detailed in Section~\ref{section_3}. Section~\ref{section_4} presents the experimental settings, metrics and  comparative results. The conclusion and future works are summarized in  Section~\ref{section_5}

\section{Problem Formulation of Lifelong Learning in AVs}\label{section_2}

\subsection{Definition of lifelong learning}
Let $f$ denote a DNN-based learner trained under lifelong learning over $T$ sequencial tasks. For task $\mathcal{T}_t$, an objective function is formulated with $N_\text{t}$ i.i.d. examples $\mathcal{E}=\{{(\mathbf{X}, \mathbf{Y})}_{j}\sim\mathcal{D}_{\mathcal{T}_i} | 1 \le i \le N, 1 \le j \le N^{\text{t}}_{\mathcal{T}_i}\}$:
\begin{equation}
    \boldsymbol{\theta}_{t}^{*} = \arg\min_{\boldsymbol{\theta}_{t}}\mathcal{L}_{t} \quad \text{with} \quad \mathcal{L}_{t} \triangleq\mathbb{E}_{(\mathbf{X},\mathbf{Y})\sim\mathcal{D}_{t}}\left( \ell\left(f_{\boldsymbol{\theta}_{t}}\left( \mathbf{X}\right), \mathbf{Y}\right)\right)
    \label{eq_single_task_1}
\end{equation}
where $\mathcal{L}_t$ denotes the task-level loss, and $\mathbb{E}[\cdot]$ represents the expectation used to compute the empirical risk. Here, $\ell(\cdot,\cdot)$ is the per-sample loss evaluated between the prediction $f_{\boldsymbol{\theta}_t}(\mathbf{X})$ and the ground-truth label $\mathbf{Y}$. The training pair $(\mathbf{X},\mathbf{Y})$ is assumed to be drawn from the task-specific distribution $\mathcal{D}_t$. The predictor for task $\mathcal{T}_t$ is denoted by $f_{\boldsymbol{\theta}_t}$. In general, different tasks are associated with different data distributions, $\forall t_1\neq t_2,\mathcal{D}_{t_1} \neq \mathcal{D}_{t_2}$.
Based on Eq.~\eqref{eq_single_task_1}, the sequential learning process from task $\mathcal{T}_1$ to the current task $\mathcal{T}_{t_c}$ is formulated as:
\begin{equation}
    \boldsymbol{\theta}_{1:t_c}^{*} = \arg\min_{\boldsymbol{\theta}_{1:t_c}} \sum_{t=1}^{t_c}\mathcal{L}_{t}
\end{equation}
where $\boldsymbol{\theta}^{*}_{1:t_c}$ denotes the optimized DNN parameters obtained after learning up to the current task $\mathcal{T}_{t_c}$. The definition of $\mathcal{L}_{t}$ is same as Eq.~\eqref{eq_single_task_1}.

\subsection{Learning objective of lifelong learning}
Memory stability characterizes a learner's capability to preserve knowledge acquired from previous tasks. Accordingly, the training objective for stability is defined as the expected loss accumulated over all past tasks:
\begin{equation}
    \mathcal{L}_{\text{MS}} = \sum_{i=1}^{c-1}\mathbb{E}_{(\mathbf{X},\mathbf{Y})\sim\mathcal{D}_{\mathcal{T}_{i}}}\left( \ell\left(f_{\boldsymbol{\theta}_{i}}\left( \mathbf{X}\right), \mathbf{Y}\right)\right)
    \label{eq_stability}
\end{equation}
where $\ell(\cdot)$ denotes the sample-wise loss. In contrast, the learning plasticity describes how effectively the DNN adapts to the current task by leveraging prior knowledge while achieving accurate predictions with limited adaptation effort. The corresponding objective is expressed as the expected loss on the current task:
\begin{equation}
   \mathcal{L}_{\text{LP}} = \mathbb{E}_{(\mathbf{X},\mathbf{Y})\sim\mathcal{D}_{\mathcal{T}_{c}}}\left( \ell\left(f_{\boldsymbol{\theta}_{c}}\left( \mathbf{X}\right), \mathbf{Y}\right)\right)
    \label{eq_plasticity}
\end{equation}

A core challenge is that emphasizing stability can slow down adaptation to new tasks, whereas prioritizing plasticity can intensify forgetting on earlier tasks. This stability-plasticity dilemma stems from the difficulty of optimizing Eq.~\eqref{eq_stability} and Eq.~\eqref{eq_plasticity} at the same time. Formally, it can be written as:
\begin{equation}
        \boldsymbol{\theta}_{1:c}^{*} = \arg\min_{\boldsymbol{\theta}_{1:c}} \mathcal{L}_{\text{MS}}+\mathcal{L}_{\text{LP}}
    \label{eq_dilemma}
\end{equation}
where $\boldsymbol{\theta}_{1:c}$ denotes the parameters of the model trained sequentially from the first $\mathcal{T}_1$ to the current task $\mathcal{T}_\text{c}$. The optimization aims to obtain $\boldsymbol{\theta}^{*}_{1:c}$ that jointly minimizes the losses of memory stability and learning plasticity.

\subsection{Stability–plasticity trade-off}
The stability--plasticity dilemma arises because each parameter update is expected to both preserve previously acquired knowledge and adapt to newly observed distributions, while conventional memory-buffer designs provide limited support for these competing goals.

For memory stability, the buffer often fails to capture sufficiently diverse and representative samples from past tasks. With a limited capacity and storage strategies that do not explicitly enforce diversity, the buffer can become biased or redundant, leaving important modes and long-tail patterns underrepresented. Consequently, $\mathcal{L}_{\text{MS}}$ is optimized on an incomplete surrogate of historical data, which increases the likelihood of forgetting under continual updates.

For learning plasticity, replay is not guaranteed to benefit adaptation to the current task. Under spatiotemporal distribution shifts, buffered samples may have weak relevance to the present data and can even induce negative transfer. Without relevance-aware retrieval, replay may contribute little to fitting the new distribution and may introduce conflicting gradients that slow optimization. This makes it difficult to reduce $\mathcal{L}_{\text{LP}}$ without degrading $\mathcal{L}_{\text{MS}}$.

\begin{figure*}[t!]
    \centering
\includegraphics[width=0.75\linewidth]{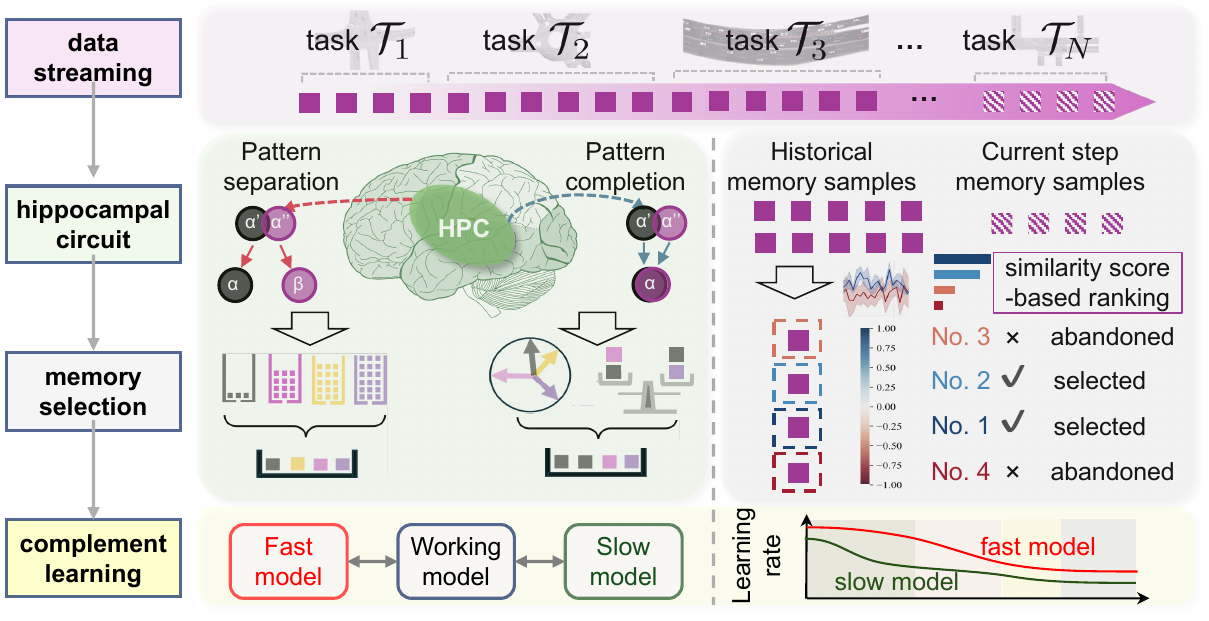}
    \caption{The overall illustration of the proposed BioMeM.}
    \label{fig_main}
\end{figure*}
\section{Biological Intelligence-inspired Lifelong Learning Paradigm}\label{section_3}

\subsection{Hippocampal circuit in the human brain}

The hippocampal circuit (HPC) offers a biologically grounded template for mitigating the stability–plasticity dilemma in lifelong learning with continuous inputs \cite{sun2025pattern}. Its two core operations, pattern separation and pattern completion, provide complementary guidance for memory construction and retrieval~\cite{kumaran2016learning}, which is illustrated in Fig.~\ref{fig_main}.

Pattern separation promotes distinctive representations by limiting overlap among similar experiences. Accordingly, it motivates a diversity-oriented buffer design that maximizes inter-sample diversity, so that stored samples remain representative. This improves coverage of historical knowledge and strengthens memory stability under continual updates.

Pattern completion, in contrast, retrieves coherent memories from partial cues by recalling information most relevant to the current context. This principle supports a relevance-driven replay scheme, in which buffer samples with high similarity to recent observations are prioritized for replay. By transferring task-relevant prior experience, selective replay enhances learning plasticity and facilitates faster adaptation under distribution shifts.

\subsection{HPC-aware functionalities design}

In replay-based lifelong learning, a memory buffer retains a compact subset of previously observed samples to summarize past experience and support rehearsal. Inspired by the hippocampal circuit, we design two complementary sample selection strategies that mirror pattern separation and pattern completion. These strategies jointly determine how samples are stored in the buffer and how task-relevant samples are retrieved for replay.
\subsubsection{Pattern separation}
The objective in Eq.~\eqref{eq_dilemma} requires the learner to adapt to data from the current task while preserving knowledge acquired from previous tasks. 
Following the lifelong learning protocol, only the training samples of the current task $\mathcal{T}_c$ and a finite memory buffer $\text{M}$ are accessible~\cite{van2020brain}. 
Under this setting, Eq.~\eqref{eq_dilemma} can be cast into a constrained optimization form:
\begin{equation}
    \begin{aligned}
        \boldsymbol{\theta}_{1:c}^{*} &= \arg\min_{\boldsymbol{\theta}_{1:c}} \ell\left(f_{\boldsymbol{\theta}_{c}}\left( \mathbf{X}^{\mathcal{D}_{\mathcal{T}_c}}\right), \mathbf{Y}^{\mathcal{D}_{\mathcal{T}_c}}\right) \\
        &  \text{s.t.} \ \ell (f_{\boldsymbol{\theta}_{c}}, \text{M}) \le \ell (f_{\boldsymbol{\theta}_{c-1}}, \text{M}),\forall~ c\in\{1,...,N\}
    \end{aligned}
    \label{eq_agem_constraint}
\end{equation}
where $\ell(f_{\boldsymbol{\theta}_c}, \text{M})$ denotes the loss evaluated on the memory buffer after training with task $\mathcal{T}_c$. 
The constraint enforces that the buffered loss does not increase compared with the previous model, thereby encouraging memory stability by preventing degradation on stored past knowledge.

Moreover, the inequality constraint in Eq.~\eqref{eq_agem_constraint} can be equivalently expressed in terms of gradient alignment:
\begin{equation}
\left \langle \frac{\partial \ell(f_{\boldsymbol{\theta}}(\mathbf{X}^{\mathcal{D}_{\mathcal{T}_c}}) , \mathbf{Y}^{\mathcal{D}_{\mathcal{T}_c} }    )}{\partial \boldsymbol{\theta}}, \frac{\partial \ell(f_{\boldsymbol{\theta}},\text{M})}{\partial \boldsymbol{\theta } }   \right \rangle \ge 0 
\label{eq_gradient_constraint}
\end{equation}
where $\langle \cdot,\cdot \rangle$ denotes the inner product.

\subsubsection{Pattern completion}
To quantify how relevant a memory sample is to the current task, gradient cosine similarity is used as the matching score. As shown in Fig.~\ref{fig_main}, we first compute the loss gradient of most recently observed sample from the current task, donoted as $\boldsymbol{g}_\text{cr}$. Defining the training batch size as $B$, $K\ge2B$ samples are uniformly drawn from the memory buffer as candidates to be potentially replayed, with their gradients $\{\boldsymbol{g}_i\}_{=1}^{K}$.


\begin{equation}
    q_i = \frac{\boldsymbol{g}_\text{cr} \cdot \boldsymbol{g}_i}{\|\boldsymbol{g}_\text{cr}\| \|\boldsymbol{g}_i\|}
\end{equation}

The score $q_i\in[-1,1]$ quantifies gradient alignment, with $-1$ indicating opposite directions and $1$ indicating identical directions. 
Candidates are ranked by $q_i$, and the top-$B$ samples are selected to form the replaying set $\text{M}_{\text{replay}}$. 
The training objective then augments the current-task loss with a replay term computed on $\text{M}_{\text{replay}}$:
\begin{equation}\label{final_update}
\mathcal{L}_{\text{train}}=
\ell\!\left(f_{\boldsymbol{\theta}_c}(\mathbf{X}^{\mathcal{D}_{\mathcal{T}_c}}),\,\mathbf{Y}^{\mathcal{D}_{\mathcal{T}_c}}\right)
+\mathbb{E}_{(\mathbf{X},\mathbf{Y})\sim \text{M}_{\text{replay}}}\!\left[\ell\!\left(f_{\boldsymbol{\theta}}(\mathbf{X}),\,\mathbf{Y}\right)\right].
\end{equation}

\subsubsection{Fast-slow complementary learning system}
BioMeM further introduces a fast-slow coupled update scheme to emulate the interaction between rapid acquisition and long-term consolidation in the brain. The model trained directly on the incoming data stream is treated as the working model, denoted as $f_{\boldsymbol{\theta}^{*}}^{\text{W}}$. 
On top of this working model, two auxiliary models are maintained in parallel, namely a fast model $f_{\boldsymbol{\theta}^{*}}^{\text{F}}$ and a slow model $f_{\boldsymbol{\theta}^{*}}^{\text{S}}$, which are intended to capture rapid and consolidated knowledge, respectively.

The working model is updated according to Eq.~\eqref{final_update}. In contrast, the fast and slow models are updated stochastically with fixed probabilities $p_{\text{F}}$ and $p_{\text{S}}$. To ensure that the fast model evolves more aggressively, $p_{\text{F}}$ and $p_{\text{S}}$ are set such that the fast component is refreshed more frequently. When an update is triggered, both auxiliary models track the working model via exponential moving averages:
\begin{equation}\label{eq_ls_update_1}
\boldsymbol{\theta}_{\text{F}} = \alpha_{\text{F}}\boldsymbol{\theta}_{\text{F}}+(1-\alpha_{\text{F}})\boldsymbol{\theta}_{\text{W}}
\end{equation}
\begin{equation}\label{eq_ls_update_2}
\boldsymbol{\theta}_{\text{S}} = \alpha_{\text{S}}\boldsymbol{\theta}_{\text{S}}+(1-\alpha_{\text{S}})\boldsymbol{\theta}_{\text{W}}
\end{equation}
where $\alpha_{\text{F}}$ and $\alpha_{\text{S}}$ are decay rates. To make the auxiliary models contribute back to the working model, predictions in Eq.~\eqref{final_update} is selected from the fast or slow model based on which yields a smaller prediction error on the chosen memory sample:
\begin{equation}\label{eq_ls_select_sample}
f_{\boldsymbol{\theta}^{*}}= \left\{\begin{array}{l}
f_{\boldsymbol{\theta}^{*}}^{\text{F}}\left( \mathbf{X}_{\text{M}}\right)\quad\textbf{if} \quad \ell\left(f_{\boldsymbol{\theta}^{*}}^{\text{F}}, \mathbf{Y}_{\text{M}}\right) \textless \ell\left(f_{\boldsymbol{\theta}^{*}}^{\text{S}}, \mathbf{Y}_{\text{M}}\right)\\
f_{\boldsymbol{\theta}^{*}}^{\text{S}}\left( \mathbf{X}_{\text{M}}\right) \quad \textbf{other}
\end{array} \right.
\end{equation}
where $(\mathbf{X}_{\text{M}},\mathbf{Y}_{\text{M}})$ denotes a sample pair retrieved from the memory buffer. 
The overall long--short update procedure is summarized in Algorithm~\ref{al_3}.

\begin{algorithm}[t!]
\SetAlgoNlRelativeSize{0} 
\SetCommentSty{textnormal} 
\SetKwComment{tcp}{$\triangleright$}{}
\caption{Fast-slow update strategy}\label{al_3}
\KwIn{The data stream $\mathcal{E}$, memory buffer $\text{M}$, learning rate $\alpha_{\text{W}}$, decaying rates $\alpha_{\text{F}}$ and $\alpha_{\text{S}}$, update rates $p_{\text{F}}$ and $p_{\text{S}}$}
\KwOut{$\boldsymbol{\theta}_{\text{F}}$, $\boldsymbol{\theta}_{\text{S}}$ and $\boldsymbol{\theta}_{\text{W}}$.}

Initialization: $\boldsymbol{\theta}_{\text{F}}=\boldsymbol{\theta}_{\text{S}}=\boldsymbol{\theta}_{\text{W}}$

\While{Training}{
$(\mathbf{X},\mathbf{Y})\sim\mathcal{E}$\;
$(\mathbf{X}_{\text{M}},\mathbf{Y}_{\text{M}})\sim\text{M}$\;
$\hat{\mathbf{Y}}^{\text{F}}_{\text{M}}=f_{\boldsymbol{\theta}^{*}}^{\text{F}}(\mathbf{X}_{\text{M}})$, $\hat{\mathbf{Y}}^{\text{S}}_{\text{M}}=f_{\boldsymbol{\theta}^{*}}^{\text{S}}(\mathbf{X}_{\text{M}})$ \;
$\hat{\mathbf{Y}}_{\text{M}}\leftarrow \hat{\mathbf{Y}}^{\text{F}}_{\text{M}}~\textbf{if}~ \ell\left(f_{\boldsymbol{\theta}^{*}}^{\text{F}}, \mathbf{Y}_{\text{M}}\right) \textless \ell\left(f_{\boldsymbol{\theta}^{*}}^{\text{S}}, \mathbf{Y}_{\text{M}}\right)~ \textbf{else}~ \hat{\mathbf{Y}}^{\text{S}}_{\text{M}}$ as Eq.~\eqref{eq_ls_select_sample}\;
Calculate total $\mathcal{L}_\text{train}$ as in Eq.~\eqref{final_update}\;
$\boldsymbol{\theta}_{\text{TF}}^{\text{W}}\leftarrow\boldsymbol{\theta}_{\text{TF}}^{\text{W}}-\alpha_{\text{W}}\nabla_{\boldsymbol{\theta}_{\text{TF}}^{\text{W}}}\mathcal{L}_\text{train} $\;
$a,b \sim \text{Uniform}(0, 1)$\;
$\boldsymbol{\theta}_{\text{F}} = \alpha_{\text{F}}\boldsymbol{\theta}_{\text{F}}+(1-\alpha_{\text{F}})\boldsymbol{\theta}_{\text{W}}\quad \textbf{if}\quad a\textless p_{\text{F}}\quad\textbf{else}\quad\boldsymbol{\theta}_{\text{F}}$ \;
$\boldsymbol{\theta}_{\text{S}} = \alpha_{\text{S}}\boldsymbol{\theta}_{\text{S}}+(1-\alpha_{\text{S}})\boldsymbol{\theta}_{\text{W}}\quad \textbf{if}\quad b\textless p_{\text{S}}\quad\textbf{else}\quad\boldsymbol{\theta}_{\text{S}}$ \;
Update memory buffer $\text{M}$\;
}
\end{algorithm}

\subsubsection{Gradient projection constraint}

To further protect the memory stability, BioMeM employs a gradient projection constraint module during memory replaying. Its key principle is to impose an inequality constraint on gradient-descent updates so that optimization on $\mathcal{L}_{\text{train}}$ does not conflict with knowledge preserved in the memory buffer.

Let $\boldsymbol{g}$ be the gradient of the total loss and $\boldsymbol{g}_{\text{M}}$ be the gradient of the average loss computed on the memory buffer. By treating $\mathcal{L}_{\text{train}}$ as the objective in place of the current-task loss in Eq.~\eqref{eq_agem_constraint}, the constraint is used to prevent an increase of the buffer loss, which serves as a proxy for degradation on previously learned knowledge. The resulting constrained optimization is written as:
\begin{equation}
    \begin{aligned}
        \boldsymbol{\theta}_{1:c}^{*} &= \arg\min_{\boldsymbol{\theta}_{1:c}} \mathcal{L}_{\text{train}} \\
        &  \text{s.t.} \ \langle \boldsymbol{g}, \boldsymbol{g}_{\text{M}} \rangle \ge 0
    \end{aligned}
\end{equation}

The above problem corresponds to a convex quadratic program with a linear inequality constraint, and its solution follows from the Karush--Kuhn--Tucker conditions~\cite{aljundi2019gradient}. In particular, the descent direction is kept unchanged when the gradients are aligned, and otherwise it is projected onto the feasible half-space:
\begin{equation}
\tilde{\boldsymbol{g}}^* =
\begin{cases}
\boldsymbol{g}, &
\text{if } \boldsymbol{g}^\top \boldsymbol{g}_{\text{M}} \geq 0, \\[6pt]
\boldsymbol{g}
- \dfrac{\boldsymbol{g}^\top \boldsymbol{g}_{\text{M}}}{\|\boldsymbol{g}_{\text{M}}\|_2^2}
\boldsymbol{g}_{\text{M}}, &
\text{if } \boldsymbol{g}^\top \boldsymbol{g}_{\text{M}} < 0.
\end{cases}
\end{equation}

The projected gradient $\tilde{\boldsymbol{g}}^*$ is then applied to update the network parameters. In practice, $\boldsymbol{g}_{\text{M}}$ is estimated using a randomly sampled mini-batch from the buffer $\text{M}$.

\section{Experiments}\label{section_4}
\subsection{Dataset}
In the case study of motion forecasting in AVs, we adopt the widely used INTERACTION dataset for behavior prediction, and select 11 sub-scenarios as continuously evolving tasks~\cite{zhan2019interaction-dataset}. The dataset covers diverse urban interaction settings across multiple cities, including intersections, roundabouts, and highways. Compared with datasets that do not explicitly distinguish scenarios, the INTERACTION dataset is more suitable for experimental design in lifelong learning.

\begin{figure}[h!]
    \centering
    \includegraphics[width=1\linewidth]{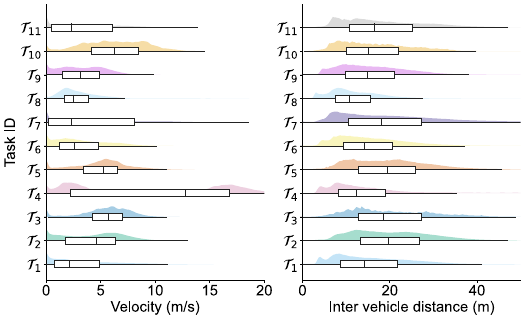}
    \caption{The distribution of distance between vehicles (left), and velocities of vehicles (right)of 11 CL tasks in experiments.}
    \label{fig:boxplot_dataset}
\end{figure}

Although the proposed BioMeM method follows a task-free lifelong learning paradigm and does not require task identifiers, an explicit task partition is helpful to standardize the evaluation protocol and ensure fair comparisons. The distributions of velocity and the inter-vehicle distance for each task are shown in Fig.~\ref{fig:boxplot_dataset}. As observed, the distributions of relative distance and vehicle speed differ markedly across scenarios.

\subsection{Experimental settings}
\subsubsection{The motion forecasting models}

The proposed BioMeM method adopts the deep neural network UQnet~\cite{li2024UQnet} as the backbone model for motion forecasting. UQnet achieved first place in the ICCV 2021 trajectory prediction challenge. The input of UQnet is an observation set $\mathbf{X}=\{\mathbf{O}, \mathbf{E}\}$, where $\mathbf{O}$ and $\mathbf{E}$ denote the historical trajectories and the environmental information, respectively. UQnet predicts the future trajectory of the target vehicle by outputting a two-dimensional spatial distribution $\hat{\mathbf{Y}}$, represented as a mesh-grid heatmap.

Assume the heatmap has a resolution of $[h\times w]$. Each grid location is indexed by $i \in [1, h]$ and $j \in [1, w]$. Each element $\hat{\mathbf{Y}}_{i,j}$ denotes the predicted probability that the target vehicle will appear at the corresponding grid cell. Finally, a local-maximum sampling strategy is applied to select $W$ candidate goal coordinates (endpoints) from the heatmap. More details of UQnet can be found in~\cite{li2024UQnet,li2024far}. In this paper, we set $W=6$.

\subsubsection{Hyper-parameters in implementation}
In our default settings of hyber-parameters, the learning rate is $1\times10^{-3}$, while the batch size is 8. For the replay module in lifelong learning, the memory buffer size is set to $|\text{M}|=1,000$ and the number of candidates is $M=16$. For motion forecasting, the observation and motion forecasting duration are 1s and 3s, respectively.

\subsubsection{Metrics}
Three kinds of metircs are applied to evaluate the performance of lifelong learning in motion forecasting.
\begin{itemize}
    \item \textbf{Motion forecasting}: Final distance error (FDE) and missing rate (MR) are selected as the basic evaluation matrics for motion forecasting. Please refer to \cite{li2024UQnet} and \cite{li2024far} for the detailed computational process. 
    \item \textbf{Memory stability}:
To quantify memory stability, we adopt backward transfer (BWT) based on FDE and MR in motion forecasting, uniformly denoted as $\text{R}$. FDE-BWT and MR-BWT measure the impact of learning the current task $\mathcal{T}_c$ on previously learned tasks $\mathcal{T}_i$ ($\forall i<c$), which is collectvely termed R-BWT as follow:
\begin{equation}
\label{eqs-bwt}
\text{R-BWT} = \frac{1}{c-1} \sum_{i=1}^{c-1}\left (\text{R}_{c,i}-\text{R}
_{i,i}  \right )
\end{equation}
    \item \textbf{Learning plasticity}:
Learning plasticity is defined as the capacity to acquire novel knowledge through training on newly accessible data, which is defined as follow:
\begin{equation}
    \text{R-CT} = \text{R}_{c,c}
\end{equation}
where $\text{R}_{c,c}$ is the test performance on the current task $\mathcal{T}_c$ after sequential training on samples from $\mathcal{T}_1$ to $\mathcal{T}_c$.
\end{itemize}

\subsection{Baselines}
We compare against (i) a non-lifelong learning baseline (\textbf{Vanilla}, the original UQnet~\cite{li2024UQnet} without lifelong learning techniques), (ii) state-of-the-art CL methods including \textbf{AdaBOP}~\cite{cheng2025AdaBOP} (orthogonal projection-based gradient constraint for stability-plasticity trade-off), \textbf{FLB}~\cite{FLB2025-sota-baseline} (bidirectional regularization with elastic weight consolidation~\cite{kirkpatrick2017EWC} injection for domain incremental learning), and DER~\cite{DER-2023-tpami} (distillation-based replay with reservoir sampling), and (iii) the proposed lifelong learning paradigm, \textbf{BioMeM}, tailored to mitigate catastrophic forgetting in sequential motion forecasting tasks.

\begin{figure*}
    \centering
    \includegraphics[width=0.9\linewidth]{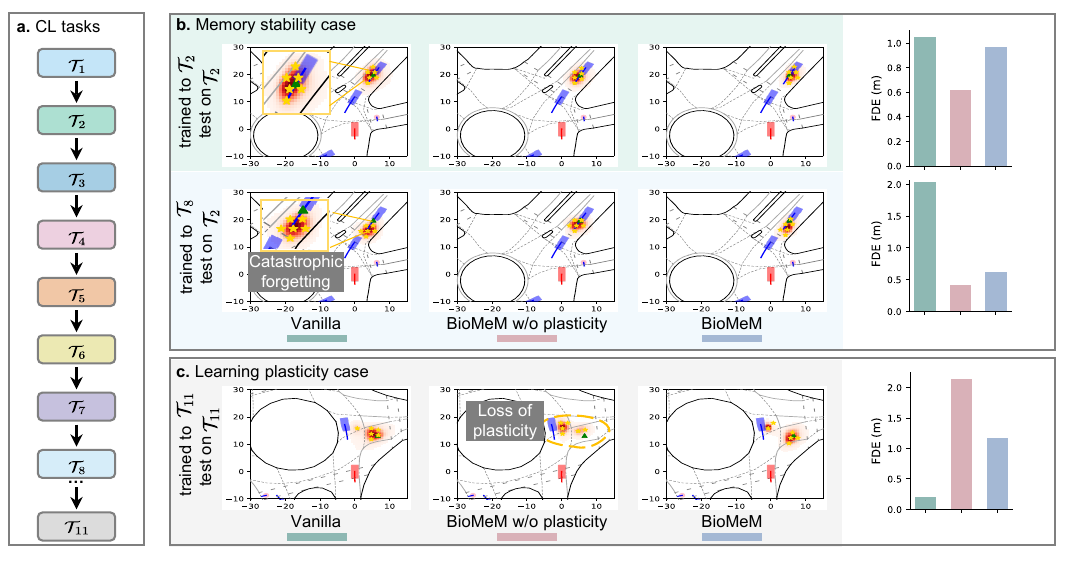}
    \caption{Case study: BioMeM addresses the stability-plastity dilemma faced by non-CL Vanilla, and ablation setting, BioMeM w/o plasticity. Yellow stars with red heatmap are the predictions of target vehicles (red rectangle) after 3 s. Ground truth is presented by green triangles. (a) Models are sequentially trained in CL tasks. (b) Vanilla suffers catstrophic forgetting. (c) The plasticity of BioMeM w/o plasticity is limited.}
    \label{fig_case}
\end{figure*}
\subsection{Experimental results and discussion}

\subsubsection{Performance comparison against baselines}
Quantitative results from Table~\ref{table-fde-main} and Table~\ref{table-mr-main} reveal that lifelong learning baselines including FLB and DER achieve notable improvements over the non-lifelong learning baseline Vanilla. Take MR-BWT as an example, the average MR-BWT of FLB is 16.196\%, which represents a reduction of 20.52\% compared to the value of 20.377\% for Vanilla. The average FDE-BWT of DER is 0.569 m, which corresponds to a decrease of 46.87\% relative to the value of 1.071 m for Vanilla. These results indicate that FLB and DER effectively mitigate the catastrophic forgetting of Vanilla. However, these two methods show poor performance in terms of learning plasticity. The FDE-CT and MR-CT of DER are very close to those of Vanilla, and most error metrics of FLB on new tasks are higher than those of Vanilla. Another lifelong learning baseline, AdaBOP, achieves certain improvements in learning plasticity relative to Vanilla. For instance, its MR-CT is 2.102\%, which is a reduction of 11.23\% compared to the value of 2.368\% for Vanilla. Nevertheless, AdaBOP delivers unsatisfactory performance in terms of memory stability, with its BWT values remaining at a high level. 

Overall, all these compared lifelong learning methods fall into the dilemma of the stability-plasticity trade-off, where improvements in one aspect come at the expense of the other. By contrast, the proposed BioMeM not only substantially reduces FDE-BWT and MR-BWT, and effectively enhances the memory stability of the non-lifelong learning model, but also delivers the best performance on new tasks among all groups. Its average MR-CT is 1.597\%, which represents a reduction of 24.02\% relative to the value of 2.102\% for AdaBOP, which exhibits strong learning plasticity.

\begin{table*}[tp]
\centering
\caption{Stage-wise comparison for FDE-based metrics}
\label{table-fde-main}
\resizebox{\textwidth}{!}{
\begin{tabular}{c
                ccccc |
                ccccc}
\toprule
Stage 
& \multicolumn{5}{c}{\textbf{Memory Stability (FDE-BWT, $\boldsymbol{\downarrow}$)}}
& \multicolumn{5}{c}{\textbf{Learning Plasticity (FDE-CT, $\boldsymbol{\downarrow}$)}} \\
& Vanilla 
& AdaBOP
& FLB
& DER
& \cellcolor{CTblue} BioMeM
& Vanilla
& AdaBOP
& FLB
& DER
& \cellcolor{CTblue} BioMeM \\
\midrule

$\mathcal{T}_1$--$\mathcal{T}_2$  
& 0.40 $\pm$ 0.51 
& 0.57 $\pm$ 0.33
& 0.06 $\pm$ 0.56
& 0.45 $\pm$ 0.15 
& \cellcolor{CTblue}\textbf{-0.12 $\pm$ 0.08}
& 1.00 $\pm$ 0.07 
& 0.97 $\pm$ 0.09
& 0.97 $\pm$ 0.04
& 0.94 $\pm$ 0.03 
& \cellcolor{CTblue}\textbf{0.84 $\pm$ 0.11} \\

$\mathcal{T}_1$--$\mathcal{T}_3$  
& 0.99 $\pm$ 0.09 
& 0.81 $\pm$ 0.17
& 0.80 $\pm$ 0.17
& 1.07 $\pm$ 0.30 
& \cellcolor{CTblue}\textbf{\textbf{0.04 $\pm$ 0.08}}
& 0.81 $\pm$ 0.02
& 0.85 $\pm$ 0.02
& 1.05 $\pm$ 0.20
& 0.84 $\pm$ 0.03 
& \cellcolor{CTblue}\textbf{0.79 $\pm$ 0.04} \\

$\mathcal{T}_1$--$\mathcal{T}_4$  
& 1.37 $\pm$ 0.23 
& 1.08 $\pm$ 0.16
& 0.80 $\pm$ 0.20
& 0.45 $\pm$ 0.09 
& \cellcolor{CTblue}\textbf{0.04 $\pm$ 0.05}
& 0.71 $\pm$ 0.05 
& \textbf{0.67 $\pm$ 0.04}
& 0.84 $\pm$ 0.18
& 0.74 $\pm$ 0.12 
& \cellcolor{CTblue}0.68 $\pm$ 0.03 \\

$\mathcal{T}_1$--$\mathcal{T}_5$  
& 1.20 $\pm$ 0.06 
& 1.88 $\pm$ 0.36
& 1.05 $\pm$ 0.46
& 0.97 $\pm$ 0.76 
& \cellcolor{CTblue}\textbf{--0.03 $\pm$ 0.05}
& 0.96 $\pm$ 0.07 
& 1.01 $\pm$ 0.06
& 0.94 $\pm$ 0.05
& 0.96 $\pm$ 0.05 
& \cellcolor{CTblue}\textbf{0.93 $\pm$ 0.07} \\

$\mathcal{T}_1$--$\mathcal{T}_6$  
& 1.22 $\pm$ 0.06 
& 1.49 $\pm$ 0.10
& 1.61 $\pm$ 0.78
& 0.67 $\pm$ 0.20 
& \cellcolor{CTblue}\textbf{0.53 $\pm$ 0.71}
& 0.72 $\pm$ 0.02 
& 0.71 $\pm$ 0.01
& 0.79 $\pm$ 0.03
& 0.73 $\pm$ 0.02 
& \cellcolor{CTblue}\textbf{0.68 $\pm$ 0.02} \\

$\mathcal{T}_1$--$\mathcal{T}_7$  
& 0.71 $\pm$ 0.12 
& 0.71 $\pm$ 0.13
& 0.67 $\pm$ 0.20
& 0.46 $\pm$ 0.08 
& \cellcolor{CTblue}\textbf{0.14 $\pm$ 0.03}
& 0.78 $\pm$ 0.01 
& 0.75 $\pm$ 0.01
& 0.83 $\pm$ 0.04
& 0.76 $\pm$ 0.02 
& \cellcolor{CTblue}\textbf{0.66 $\pm$ 0.10} \\

$\mathcal{T}_1$--$\mathcal{T}_8$  
& 1.96 $\pm$ 0.08 
& 1.50 $\pm$ 0.05
& 1.44 $\pm$ 0.25
& 0.44 $\pm$ 0.04 
& \cellcolor{CTblue}\textbf{0.12 $\pm$ 0.03}
& 0.60 $\pm$ 0.03 
& 0.60 $\pm$ 0.01
& 0.64 $\pm$ 0.03
& \textbf{0.59 $\pm$ 0.01}
& \cellcolor{CTblue}0.62 $\pm$ 0.05 \\

$\mathcal{T}_1$--$\mathcal{T}_9$  
& 1.47 $\pm$ 0.18 
& 1.38 $\pm$ 0.23
& 1.50 $\pm$ 0.26
& 0.49 $\pm$ 0.14 
& \cellcolor{CTblue}\textbf{0.13 $\pm$ 0.04}
& 0.74 $\pm$ 0.02 
& 0.72 $\pm$ 0.02
& 0.77 $\pm$ 0.04
& 0.74 $\pm$ 0.01 
& \cellcolor{CTblue}\textbf{0.69 $\pm$ 0.04} \\

$\mathcal{T}_1$--$\mathcal{T}_{10}$  
& 0.48 $\pm$ 0.14 
& 0.63 $\pm$ 0.06
& 0.39 $\pm$ 0.04
& 0.34 $\pm$ 0.05 
& \cellcolor{CTblue}\textbf{0.11 $\pm$ 0.02}
& 0.74 $\pm$ 0.03 
& 0.74 $\pm$ 0.06
& 0.70 $\pm$ 0.02
& 0.68 $\pm$ 0.02 
& \cellcolor{CTblue}\textbf{0.60 $\pm$ 0.08} \\

$\mathcal{T}_1$--$\mathcal{T}_{11}$  
& 0.91 $\pm$ 0.13 
& 0.63 $\pm$ 0.05
& 0.70 $\pm$ 0.09
& 0.35 $\pm$ 0.15 
& \cellcolor{CTblue}\textbf{0.08 $\pm$ 0.02}
& 0.56 $\pm$ 0.04 
& 0.55 $\pm$ 0.02
& 0.58 $\pm$ 0.03
& 0.56 $\pm$ 0.02 
& \cellcolor{CTblue}\textbf{0.53 $\pm$ 0.12} \\

\midrule
Avg.  
& 1.071
& 1.068
& 0.902
& 0.569
& \cellcolor{CTblue}\textbf{0.104}
& 0.762
& 0.757
& 0.811
& 0.754
& \cellcolor{CTblue}\textbf{0.702} \\

\bottomrule
\end{tabular}
}
\end{table*}
\begin{table*}[tp]
\centering
\caption{Stage-wise comparison for MR-based metrics}
\label{table-mr-main}
\resizebox{\textwidth}{!}{
\begin{tabular}{c ccccc | ccccc}
\toprule
Stage 
& \multicolumn{5}{c}{\textbf{Memory Stability (MR-BWT, $\boldsymbol{\downarrow}$)}}
& \multicolumn{5}{c}{\textbf{Learning Plasticity (MR-CT, $\boldsymbol{\downarrow}$)}} \\
& Vanilla 
& AdaBOP
& FLB
& DER
& \cellcolor{CTblue} BioMeM
& Vanilla
& AdaBOP
& FLB
& DER
& \cellcolor{CTblue} BioMeM \\
\midrule

$\mathcal{T}_1$--$\mathcal{T}_2$  
& 9.73 $\pm$ 15.51 
& 15.39 $\pm$ 10.96
& --0.93 $\pm$ 16.62
& 9.88 $\pm$ 3.37 
& \cellcolor{CTblue}\textbf{--4.58 $\pm$ 2.32}
& 7.52 $\pm$ 2.22 
& 6.23 $\pm$ 2.08
& 6.57 $\pm$ 1.07
& 5.71 $\pm$ 0.81 
& \cellcolor{CTblue}\textbf{3.24 $\pm$ 0.88} \\

$\mathcal{T}_1$--$\mathcal{T}_3$  
& 24.07 $\pm$ 2.93 
& 21.88 $\pm$ 3.51
& 18.04 $\pm$ 2.22
& 25.81 $\pm$ 4.20 
& \cellcolor{CTblue}\textbf{0.52 $\pm$ 1.71}
& \textbf{0.84 $\pm$ 0.34} 
& 1.82 $\pm$ 0.40
& 7.00 $\pm$ 5.76
& 1.68 $\pm$ 0.59 
& \cellcolor{CTblue}2.39 $\pm$ 0.84 \\

$\mathcal{T}_1$--$\mathcal{T}_4$  
& 35.12 $\pm$ 5.14 
& 28.59 $\pm$ 5.66
& 22.23 $\pm$ 6.35
& 13.56 $\pm$ 2.95 
& \cellcolor{CTblue}\textbf{0.99 $\pm$ 0.21}
& \textbf{0.80 $\pm$ 0.20} 
& 0.89 $\pm$ 0.27
& 5.43 $\pm$ 5.36
& 3.23 $\pm$ 3.56 
& \cellcolor{CTblue}1.01 $\pm$ 0.83 \\

$\mathcal{T}_1$--$\mathcal{T}_5$  
& 23.80 $\pm$ 1.01 
& 29.82 $\pm$ 5.43
& 19.55 $\pm$ 3.52
& 16.47 $\pm$ 11.34 
& \cellcolor{CTblue}\textbf{--0.89 $\pm$ 0.64}
& 4.81 $\pm$ 1.22 
& 5.16 $\pm$ 0.54
& 4.64 $\pm$ 1.30
& 5.11 $\pm$ 1.90 
& \cellcolor{CTblue}\textbf{3.15 $\pm$ 0.10} \\

$\mathcal{T}_1$--$\mathcal{T}_6$  
& 22.78 $\pm$ 1.57 
& 22.15 $\pm$ 0.53
& 26.21 $\pm$ 10.56
& 18.96 $\pm$ 6.38 
& \cellcolor{CTblue}\textbf{4.88 $\pm$ 3.25}
& 1.44 $\pm$ 0.78 
& 0.90 $\pm$ 0.15
& 1.80 $\pm$ 0.59
& 0.96 $\pm$ 0.08 
& \cellcolor{CTblue}\textbf{0.84 $\pm$ 0.31} \\

$\mathcal{T}_1$--$\mathcal{T}_7$  
& 14.71 $\pm$ 1.20 
& 16.77 $\pm$ 1.61
& 14.08 $\pm$ 1.33
& 10.43 $\pm$ 2.34 
& \cellcolor{CTblue}\textbf{3.15 $\pm$ 0.87}
& 4.81 $\pm$ 0.40 
& 3.95 $\pm$ 0.35
& 5.88 $\pm$ 1.19
& 4.58 $\pm$ 0.79 
& \cellcolor{CTblue}\textbf{2.31 $\pm$ 1.52} \\

$\mathcal{T}_1$--$\mathcal{T}_8$  
& 34.41 $\pm$ 2.32 
& 29.99 $\pm$ 1.42
& 28.44 $\pm$ 3.57
& 11.80 $\pm$ 1.08 
& \cellcolor{CTblue}\textbf{2.91 $\pm$ 0.83}
& 0.00 $\pm$ 0.00 
& 0.00 $\pm$ 0.00
& 0.00 $\pm$ 0.00
& 0.00 $\pm$ 0.00 
& \cellcolor{CTblue}0.41 $\pm$ 0.43 \\

$\mathcal{T}_1$--$\mathcal{T}_9$  
& 18.42 $\pm$ 2.61 
& 17.47 $\pm$ 3.42
& 17.38 $\pm$ 6.38
& 10.02 $\pm$ 1.40 
& \cellcolor{CTblue}\textbf{1.89 $\pm$ 0.64}
& 1.54 $\pm$ 0.29 
& 1.23 $\pm$ 0.39
& 2.08 $\pm$ 0.95
& 1.47 $\pm$ 0.58 
& \cellcolor{CTblue}\textbf{1.03 $\pm$ 0.33} \\

$\mathcal{T}_1$--$\mathcal{T}_{10}$  
& 9.06 $\pm$ 2.33 
& 12.45 $\pm$ 1.67
& 7.80 $\pm$ 0.64
& 7.91 $\pm$ 0.79 
& \cellcolor{CTblue}\textbf{1.41 $\pm$ 0.62}
& 1.26 $\pm$ 0.55 
& \textbf{0.42 $\pm$ 0.23}
& 1.17 $\pm$ 0.41
& 1.17 $\pm$ 0.24 
& \cellcolor{CTblue}0.88 $\pm$ 0.37 \\

$\mathcal{T}_1$--$\mathcal{T}_{11}$  
& 11.67 $\pm$ 0.96 
& 10.72 $\pm$ 0.57
& 9.16 $\pm$ 1.33
& 7.86 $\pm$ 2.68 
& \cellcolor{CTblue}\textbf{1.21 $\pm$ 0.44}
& 0.66 $\pm$ 0.23 
& 0.42 $\pm$ 0.23
& 0.72 $\pm$ 0.15
& \textbf{0.42 $\pm$ 0.09} 
& \cellcolor{CTblue}0.71 $\pm$ 0.13 \\

\midrule
Avg.  
& 20.377
& 20.523
& 16.196
& 13.270
& \cellcolor{CTblue}\textbf{1.149}
& 2.368
& 2.102
& 3.529
& 2.433
& \cellcolor{CTblue}\textbf{1.597} \\

\bottomrule
\end{tabular}
}
\end{table*}

\subsubsection{Analysis of memory buffer}
\begin{figure}[t!]
    \centering   
    \includegraphics[width=0.8\linewidth]{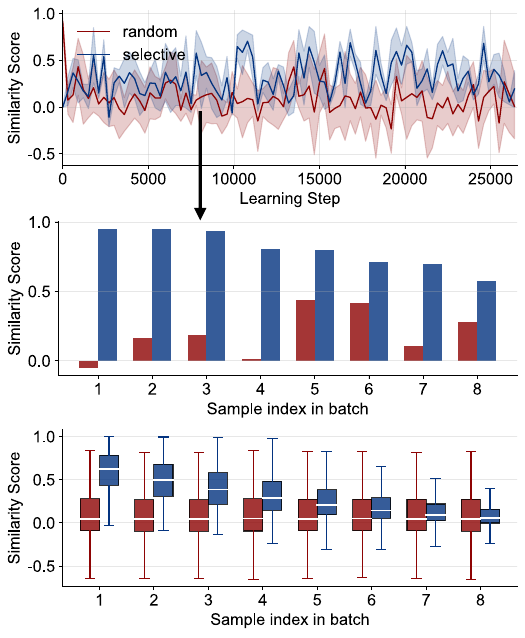}
\caption{Similarity scores of replayed memory samples by random sampling and selective sampling. (a). The variation with learning steps. (b). The detailed similarity score at one specific learning step. (c). The comparision in the distribution of Similarity scores.}
    \label{fig_score}
\end{figure}

We compare the differences between random sampling and the proposed selective sampling on replay samples. Specifically, we define the cosine similarity between newly encountered samples of the current task and sampled memory samples as the similarity score. We record the scores of memory samples obtained by the two strategies during training, as shown in Fig~\ref{fig_score}. Random sampling marked by the red curve achieves lower scores than selective sampling in dark blue. From the boxplot on the right of Fig~\ref{fig_score}, most scores of selective sampling are positive and close to 0.5 and 1.0, while random sampling generates many negative values. These results prove that the proposed selective sampling effectively picks samples closer to the current task distribution, and boosts model plasticity through memory replay.

\subsubsection{Case study in motion forecasting}

Fig.~\ref{fig_case} presents a case study of memory stability and learning plasticity for motion forecasting. As shown in Fig.~\ref{fig_case}(b), all three models achieve favorable performance on task $\mathcal{T}_2$ immediately after training, with predicted positions (yellow stars) closely matching the ground truth (green triangles). After learning up to task $\mathcal{T}_8$, Vanilla exhibits substantial errors and severe catastrophic forgetting. Our BioMeM and its ablation variant (BioMeM w/o plasticity) alleviate forgetting and yield higher prediction accuracy than Vanilla. In the plasticity evaluation (Fig.~\ref{fig_case}(c)), BioMeM w/o plasticity shows large prediction errors due to limited plasticity, while BioMeM maintains high precision. Vanilla has good plasticity but fails on old tasks due to forgetting.

\section{Conclusion and Future Work}\label{section_5}

To alleviate the stability–plasticity dilemma, a biological intelligence-inspired lifelong learning paradigm, BioMeM, is proposed for AVs.  BioMeM operationalizes key hippocampal circuit functions by combining diversity-oriented memory construction and relevance-aware selective replay, which are guided by pattern separation and pattern completion, respectively. BioMeM couples diversity-oriented memory formation, motivated by pattern separation, with relevance-driven selective replay, motivated by pattern completion. Extensive experiments on lifelong motion forecasting show that BioMeM consistently achieves a stronger balance between memory stability and learning plasticity, significantly reducing catastrophic forgetting on past tasks while improving accuracy on newly encountered ones. These results suggest a practical pathway for post-deployment performance growth in DNN-based intelligent transportation systems. 


\section*{Acknowledgment}
The authors would like to thank the support of NTU AI-for-X Postdoctoral Fellowship of National Research Foundation (NRF) under Grant 026374-00006.

\bibliographystyle{IEEEtran} 
\bibliography{ref}{}

\end{document}